\documentclass[10pt,journal,compsoc]{IEEEtran}
\usepackage{amsmath,amssymb,graphicx,booktabs,mathptmx}
\usepackage[nocompress]{cite}
\usepackage[hidelinks]{hyperref}
\def\PaperAuthors{}
\def\PaperAffiliation{}
\def\CodeURL{}

\ifx\PaperAuthors\empty
  \def\PaperAuthors{Vasileios Sevetlidis, Vasileios Arampatzakis, George Pavlidis\\\small{Athena Research Center}}
\fi
\ifx\PaperAffiliation\empty
  \def\PaperAffiliation{Corresponding author: vasiseve@athenarc.gr}
\fi
\ifx\CodeURL\empty
  \newcommand{\PreprintCodeLink}{\textit{\url{https://github.com/vasiseve/circular-returns.git}}}
\else
  \newcommand{\PreprintCodeLink}{\begingroup\urlstyle{same}\expandafter\url\expandafter{\CodeURL}\endgroup}
\fi

\hypersetup{pdftitle={When Is It Worth Recognizing an Image Again? Balanced Circular Returns for Visual Screening},pdfauthor={\PaperAuthors}}
\newcommand{\E}{\mathbb E}
\newcommand{\V}{\operatorname{Var}}
\newcommand{\bal}{G_{\mathrm{bal}}}
\newcommand{\sh}{G_{\mathrm{sh}}}
\newcommand{\pos}[1]{(#1)_+}
\newtheorem{theorem}{Theorem}
\newtheorem{cor}{Corollary}
\begin{document} 
\title{When Is It Worth Recognizing an Image Again?\\Balanced Circular Returns for Visual Screening}
\ifx\PaperAffiliation\empty
  \author{\PaperAuthors}
\else
  \author{\PaperAuthors\thanks{\PaperAffiliation}}
\fi
\IEEEtitleabstractindextext{%
\begin{abstract}
A visual screen selects images for verification using a random representation of each image. Why evaluate an image again once its label is known? In a prevalence estimate, a positive that rarely triggers the screen represents many images. We estimate its weight by counting moves to the next proposal on a circle of representations. Every order gives an unbiased estimate at the same expected inference cost. We show that the order controls both estimation variance and the work left on the last unfinished image. Among single-return layouts, spacing guaranteed proposals evenly and randomly assigning neural masks minimizes worst-case variance for every number of missed masks. The same construction bounds follow-up depth. Across four image datasets we evaluate the design on measured transformer decisions. On 64-mask satellite image banks, balancing reduced variance by 29.3\% relative to shuffling. At the same mean cost of 254 additional evaluations per task, the expected maximum depth fell from 19.75 to 12.08 evaluations. These are exact design comparisons on the measured banks. The rule needs no pilot study. We report live timings separately and show how the choice changes when verification can be reassigned.
\end{abstract}
}
\makeatletter
\IEEEaftertitletext{\begin{minipage}{\textwidth}
\def\@captype{figure}\centering
\includegraphics[width=.94\textwidth]{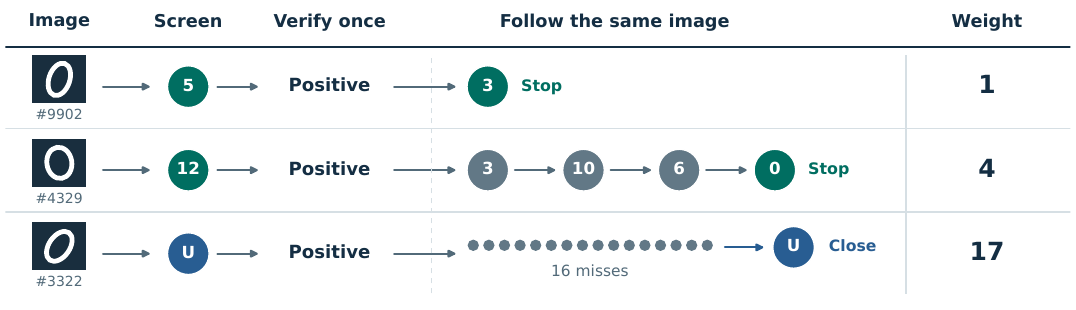}
\caption{Three recorded paths for the MNIST target zero. Each image receives one label. Numbers identify masks. A neural proposal appears in green and a miss in gray. The blue U always proposes. Starting just after the screen, count moves up to and including the next proposal. The last path closes at U after 16 misses. Its weight is 17 for 16 neural calls. Digit glyphs are schematic. Indices and outcomes come from the live run.}
\label{fig:seq}
\end{minipage}\par\vspace{1.05\baselineskip}}
\makeatother
\maketitle

\section{Introduction}
\IEEEPARstart{A}{n} analyst wants to know what fraction of a satellite archive contains a particular land use. A classifier has already screened the archive. A verifier has checked every image the screen proposed. The labels are final, but the analyst can still run the classifier on different representations of those images. Why spend computation on an image whose label is known?

Consider two verified positives. The first would have reached the verifier under almost any representation. The second needed a fortunate choice of visible patches. Counting the two equally underrepresents images like the second. To estimate prevalence, we need to know how often each positive would have entered the sample. Evaluating every representation gives the answer, at a cost that grows with the size of the representation bank.

Figure~\ref{fig:seq} illustrates an alternative on handwritten digits. Place the available representations in a circle. Start at the index that sent the image to verification. For a confirmed positive, evaluate successive representations until the screen proposes the image again. Use the distance to that proposal as its weight. An unconditional entry sends any image to verification when drawn initially. Encountered later, it ends the count without requesting a second label. The three positives contribute 1, 4 and 17 to the estimated number of zeros. The mask indices have no numerical role in these weights.

Why should this work? The gaps between proposals partition the circle. Their lengths always sum to its size. A uniform start therefore gives each positive an expected contribution of one, including the starts on which it is missed. The same partition counts every neural evaluation exactly once across all proposing starts. Rearrangement leaves both expectations unchanged.

The freedom to rearrange matters twice. Long gaps give some verified positives large, variable weights. They can also leave a few images running after most of a batch has finished. We ask whether one order can control both effects \emph{before} we know which neural representations will succeed.

Our starting observation is that two banks with identical proposal probabilities can yield different levels of precision under random shuffling. The number of proposing indices, which we call \emph{recognition multiplicity}, determines the gain from a shuffled return. More surprisingly, even with the bank itself fixed, the positions of the known unconditional entries affect that gain. These positions are a design choice.

We make three contributions. First, we give a common counting identity for statistical weights and follow-up work. It yields an optimal layout for a single circular return under unknown mask outcomes, together with a bound on the depth of every path. Second, we quantify the effect at fixed exploration probability on measured recognition banks. We compare layouts at equal expected work and give cached independent returns the advantage of choosing their operating points using the audited populations. Third, we translate the result into a procedure for existing screening logs, including confidence limits and a rule for reserving a finite inference budget. We distinguish this decision from the separate choice of which images to verify.

\section{Related Work}
\subsection{Inclusion probabilities and repeated sampling}
Inverse inclusion weighting dates to Horvitz and Thompson~\cite{ht}. When the sampling design can be replicated, Fattorini~\cite{fatt,fatta} estimates inclusion probabilities computationally. Geometric resampling~\cite{neu} estimates reciprocal selection probabilities through repeated draws. In our problem, the selected unit is an image and a repeat invokes the proposal rule on that same image. We take independent resampling as a baseline. The design variable we study is the placement of known proposals among unknown decisions in a finite indexed bank.

\subsection{Order, spacing and stopping}
Systematic sampling exploits the order of a population frame~\cite{coch}. Gap-based inverse sampling uses the distance after a rare event to control survey effort~\cite{gap}. Here the ordering acts \emph{within} one image after a uniform index has determined its inclusion. The goal is to estimate that image's weight while preserving the original verification sample. Finite order statistics~\cite{oneill} give the shuffled gap law. As comparisons for unequal-probability sampling illustrate~\cite{naiman}, the choice of replacement alone does not determine efficiency. We use the known locations of guaranteed proposals to control the lengths of otherwise unobserved runs.

\subsection{Visual recognition and label allocation}
Patch tokens in vision transformers~\cite{vit,deit,dino} let us vary the visible information without retraining the encoder. Masked agreement has also been used for visual adaptation~\cite{pacmac}. We condition on the realized binary decisions. Our results allow correlated masks and an image-dependent bank provided its indexed decisions remain fixed.

Active testing~\cite{kossen} and active statistical inference~\cite{active} allow the analyst to choose which population units receive labels. Survey difference estimators~\cite{sarndal} and prediction-powered inference~\cite{ppi} use sampled residuals to correct predictions. Calibration~\cite{calibeat}, selective predictor routing~\cite{amppi} and prevalence estimation by extrapolation~\cite{ce} address related allocation and transfer questions. We use stratified residual correction to measure what changes when the verifier can reach additional images. Its unbiasedness follows from probability sampling of the residuals. The circular estimator instead keeps the proposal rule and its verification requests fixed.

\section{Why the Order Matters}
\subsection{The screen and the estimand}
Fix a pool of $N$ images with reference labels $y_i\in\{0,1\}$. Our target is its realized prevalence $\pi=N^{-1}\sum_i y_i$. For each image the bank has $B\ge1$ neural indices and $A\ge1$ unconditional entries, denoted U. A neural index specifies a deterministic binary decision, for example a thresholded classifier score on a particular set of patches. A U entry always proposes. If $h_i$ neural indices propose, write
\[
 M=A+B,\quad K_i=A+h_i,\quad D_i=B-h_i,\quad q_i=K_i/M.
\]
We know which entries are unconditional. Learning a fresh neural decision costs one masked execution. Each image starts at a uniform index independently of the others. A proposal requests one correct label, including when a U entry is drawn or a neural decision is a false positive. We initially assume all proposals can be verified.

Write $P_i$ for the proposal indicator and $W_i$ for the weight returned on a verified positive. Set $Z_i=P_i y_i W_i$, interpreted as zero whenever no positive is verified. Then $\widehat\pi=N^{-1}\sum_i Z_i$. All expectations condition on the images, labels and indexed decisions. They average over the randomized design, including the initial screen.

Suppress $i$ and fix a positive. If $\E[W\mid P=1]=1/q$, then $\E Z=1$ and
\begin{equation}
 \V Z=\underbrace{q^{-1}-1}_{w}
       +q\V(W\mid P=1).
 \label{eq:split}
\end{equation}
The first term remains even when this estimator uses the exact reciprocal. We call it the selection term. With independent designs across images, the variance of $\widehat\pi$ is the sum of the positive images' count variances divided by $N^2$. Negatives contribute zero.

\subsection{One return on a fixed circle}
Arrange the indices in a directed circle independently of the uniform starting index. After a proposing start on a positive, take one step at a time until the next proposal. Count the last step. If the starting entry is the sole proposal, the path closes there with weight $M$. Its cached result suffices. No new label is requested.

Let $g_1,\ldots,g_K$ be consecutive distances between proposals. The uniform start puts probability $1/M$ on each of the $K$ paths and the remaining probability on zero. Thus, for \emph{every} circle,
\begin{equation}
 \E Z=\frac{\sum_jg_j}{M}=1,\qquad
 \V Z=\frac1M\sum_{j=1}^K g_j(g_j-1).
 \label{eq:gaps}
\end{equation}
Let $C$ count additional neural calls, zero on a missed start. Exclude the start of each gap and include its endpoint. The gaps visit each neural index exactly once in total. The only possible return to the start is to a U entry. Consequently
\begin{equation}
 \E C=B/M,\qquad \E C_{\rm total}=(N+N\pi)B/M ,
 \label{eq:cost}
\end{equation}
where the first equality concerns a population positive and the second includes the initial screen. The mean includes starts with no follow-up. For example, with 10\% prevalence the follow-up adds 10\% to the expected neural work of the initial screen. Bank construction, verification and execution time are separate costs.

\subsection{What a uniform shuffle loses}
Let $\sh$ uniformly permute the whole circle. Conditional on a proposing start, the other $K-1$ proposals occupy a uniform subset of the remaining $M-1$ positions. The first gap $G$ therefore satisfies
\[
 \Pr(G>t\mid P=1)=
 \frac{\binom{M-1-t}{K-1}}{\binom{M-1}{K-1}},
 \qquad 0\le t<M .
\]
This includes closure for $K=1$. Summing the tail and its first moment (Supplement S1) gives
\begin{equation}
  V_{\rm sh}=\V Z_{\rm sh}=\frac{2(M-K)}{K+1}.
  \label{eq:shuffle}
\end{equation}
For comparison, repeatedly draw uniform indices with replacement until the next proposal. The geometric waiting time gives count variance $2w$. Averaging three independent waiting times gives $4w/3$ by (\ref{eq:split}). A cached result saves an execution but still counts as a draw.

For $K<M$ the proportional reduction from replacing one independent return by one shuffled return is $1/(K+1)$. This is a reduction in the \emph{unconditional count variance}, including initial selection. Duplicating every index $s$ times preserves $q$ but changes the reduction to $1/(sK+1)$. The example concerns statistical weights. Duplicated masks could share inference results.

The pool reduction is a $w_i$-weighted mean over positives and cannot exceed $1/(A+1)$ when selection variance is positive. For $A\ge2$ a shuffled return therefore cannot have lower variance than three independent returns. This statement compares variances at their respective costs. Does the penalty persist if we place the U entries deliberately?

\begin{figure}[!t]
\centering\includegraphics[width=.94\columnwidth]{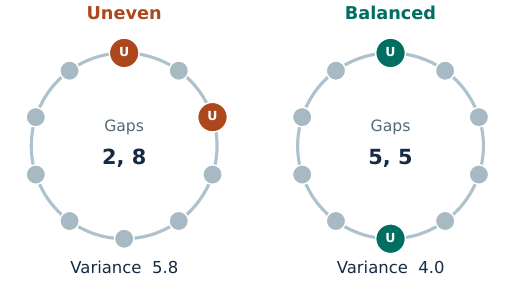}
\caption{One positive missed by all eight neural masks. Either U can start the return. Moving one U preserves the selection probability $1/5$ and the mean of 0.8 extra neural calls per population positive. Each gap occurs with probability $1/10$ and a missed start contributes zero. The right-hand variance equals the selection term, 4.}
\label{fig:example}
\end{figure}

\subsection{Balancing a circle of unknown decisions}
Let $\ell_a$ count neural positions between unconditional entry $a$ and the next U, so $\sum_{a=1}^A\ell_a=B$. Figure~\ref{fig:example} shows the simplest reason to avoid long blocks. In the general case, a neural proposal can split any block at a location unknown before inference.

Our rule $\bal$ takes every length to be $\lfloor B/A\rfloor$ or $\lceil B/A\rceil$, with the appropriate number of each. It assigns neural indices uniformly at random to the resulting slots and uses the first circular return. The following theorem treats the number of misses as fixed for analysis. The rule does not need it as input.

\begin{theorem}[Balanced circular return]\label{thm:balance}
Fix $A,B$ and an image known to the evaluator to be positive. Suppose exactly $D$ neural indices miss. For fixed lengths $\ell$ and a uniform assignment of neural identities, write $p_t=\binom Dt/\binom Bt$ for $0\le t\le B$, with an infeasible numerator set to zero. Write $x_+=\max(x,0)$. Then
\begin{align}
 \E\pos{Z-t}&=\frac{p_t}{M}\sum_{a=1}^A\pos{\ell_a-t+1},\label{eq:zpart}\\
 \E\pos{C-t}&=\frac{p_t}{M}\sum_{a=1}^A\pos{\ell_a-t}.\label{eq:cpart}
\end{align}
Among randomized circular orders chosen independently of the start and without knowledge of the missed identities, $\bal$ minimizes the worst case over sets of $D$ misses for both quantities, simultaneously for every integer $t$ and every $D$. It minimizes worst-case count variance in the same class and needs at most $\lceil B/A\rceil$ additional masked executions per followed positive.
\end{theorem}

\begin{IEEEproof}
For work, count the neural positions billed after the first $t$ neural calls of their gap. A neural position qualifies exactly when the preceding $t$ positions are neural misses. Each qualifying endpoint lies on precisely one path from a proposing start. In a block of length $\ell_a$ there are $\pos{\ell_a-t}$ possible endpoints. Each required run consists entirely of misses with probability $p_t$. Division by $M$ averages over starts. For the weight, the unconditional endpoint is also eligible. This gives one more possible position in each sufficiently long block, proving (\ref{eq:zpart}) and (\ref{eq:cpart}).

Both sums are convex in the individual lengths. Transferring one slot from a longest to a shortest block whenever their lengths differ by at least two cannot increase either sum. Iterating gives the balanced lengths. For an arbitrary randomized order, average the criterion over a uniform set of $D$ missed identities. Conditional on that order the average is exactly the corresponding expression above, hence at least the balanced value. The worst miss set costs at least this average. Uniform neural assignment in $\bal$ attains the balanced value for every such set.

Finally, $Z$ is a nonnegative integer with mean one, so
\begin{equation}
 \V Z=2\sum_{t=1}^B\E\pos{Z-t}.
 \label{eq:variance}
\end{equation}
The same averaging and balancing argument applies to the sum. No traversal crosses a second block, giving the depth bound.
\end{IEEEproof}

A uniform shuffle is a mixture over block lengths. Thus $\bal$ weakly improves its variance for every bank. Improvement is strict exactly when $A\ge2$ and $D\ge2$ for the positive in question. At $t=2$ the sum in (\ref{eq:zpart}) equals $B$ minus the number of nonempty blocks. Shuffling can leave fewer blocks occupied than balancing when $A,B\ge2$. For $D\le1$ no layout-dependent term remains, and for $A=1$ there is a single length.

\subsection{When does the last image finish?}
Equations (\ref{eq:zpart}) and (\ref{eq:cpart}) differ by one slot. The final U adds a statistical step but consumes no neural call. The second equality controls the work left after each active image has received up to $t$ calls. It also controls the last image in a pool.

\begin{cor}\label{cor:last}
For independent starts and independently randomized layouts across images, the balanced return has no larger $\E\max_i C_i$ than the shuffled return. For every fixed budget $L$, it also has no larger $\E\pos{\sum_i C_i-L}$.
\end{cor}
\begin{IEEEproof}
The means of the individual costs coincide. A convex function on their finite integer support is an affine function plus nonnegative multiples of $x\mapsto\pos{x-t}$, by taking second differences. Equation~(\ref{eq:cpart}) therefore orders the expectations of every convex function of a single cost. Fixing the other costs makes both functions in the claim convex in the remaining one. Condition on those costs and replace the independent shuffled variables one at a time.
\end{IEEEproof}

This comparison concerns expectations. Individual tail probabilities can cross. Batch counts with a finite capacity involve rounding and require a separate calculation. The theorem leaves open the choice among other stopping rules, policies with information about mask identities and designs that change who is verified.

\section{Using the Layout in a Screening System}
\subsection{Starting from an existing verification log}
A system can implement $\bal$ without storing a complete circle. Suppose $B=Ab$, as in our experiments. For each confirmed positive read the logged initial index. If it is U, draw an ordered sample of $b$ distinct masks. If it is neural, draw its slot $J$ uniformly from $1,\ldots,b$ and sample $b-J$ other masks in random order without replacement. Read only the masks needed to reach the next proposal. If none proposes, count one final step into U. A neural start in the last slot has weight one and needs no further network call.

\begin{table}[!t]
\centering\footnotesize
\caption{First return for a logged index when $B=Ab$. The initial screen has already been run. Each loop iteration performs one neural evaluation.}
\label{tab:rule}
\begin{tabular}{@{}p{.91\columnwidth}@{}}
\toprule
\textbf{Input} \quad Bank, initial index $s$ and verification record.\\
\midrule
If the screen missed or verification gave a negative, return 0.\\[2pt]
If $s$ is unconditional, let $l=b$.\\
Otherwise draw $J$ uniformly from $1,\ldots,b$ and let $l=b-J$.\\[2pt]
For $j=1,\ldots,l$ do\\
\quad Draw a uniform unused neural index, excluding $s$.\\
\quad If it proposes, return $j$.\\[2pt]
Return $l+1$ for the final move into U.\\
\bottomrule
\end{tabular}
\end{table}

The procedure in Table~\ref{tab:rule} samples the unvisited suffix of a balanced block conditional on the known start. It preserves the realized verification requests exactly. The unbiasedness and variance comparisons still average over the original random starts. A fixed list of verified images alone cannot identify how many positives the screen missed. The supplement gives the rule for unequal block lengths.

If no neural mask proposes, all balanced gaps have length $b+1$. The positive's weight is exact on selection, leaving count variance $b$. Under uniform shuffling its variance is $2B/(A+1)$, approaching $2b$ as the bank grows at fixed $b$. At unconditional probability $1/17$, a bank of 64 masks with four U entries has the same maximum balanced follow-up depth as 16 masks with one U. A designer choosing a bank from scratch can already obtain this bound with 16 masks and one U. Balancing is useful when a larger bank is already in service.

\subsection{What can be promised under a hard limit?}
A per-image depth bound permits a simple reservation policy. After screening, let $H$ images be verified positive and suppose $F$ additional neural calls are available. Reserve $d=\lceil B/A\rceil$ calls per complete balanced path, or $d=B$ for a shuffle. Follow a simple random sample $\mathcal S$ of size $f=\min(H,\lfloor F/d\rfloor)$ among those positives. For $H>0$ and $f\ge1$ use
\begin{equation}
 \widehat\pi_F=\frac1N\left[H+\frac Hf
       \sum_{i\in\mathcal S}(W_i-1)\right].
 \label{eq:reserve}
\end{equation}
Conditional on all potential paths, each excess weight enters with probability $f/H$. Thus the estimator preserves the unrestricted mean. This conservative policy does not recycle unused work. It allows a comparison at a common ceiling and a control at a common number of reserved paths.

If $H=0$ return zero. If $H>0$ and $F<d$, this reservation rule is infeasible. A total allowance of $N+d$ executions suffices in advance to screen the pool and reserve one complete path. With a separate cap on labels, uniformly verify $m\ge1$ of $L>0$ proposals, use the resulting $H$ and multiply (\ref{eq:reserve}) by $L/m$. Return zero when $L=0$. One must reserve enough work before drawing the sample. Giving zero credit to paths abandoned at a deadline can bias the estimate. Supplement S4 describes recycling reservations across groups.

\subsection{Uncertainty from the same observations}
We give a prevalence interval for the unrestricted balanced design when $B=Ab$. Write $p=1/(b+1)$. Generate a potential uniform neural index independently of the indicator of an unconditional start. For a neural start use this index on the screen. For a U start couple it to the first neural successor, which is uniform under the layout. We observe its result on every U positive.

Conditional on these potential choices, suppose $D_+$ positives would be detected by the neural index and $R$ missed. The former are all verified. Among the latter, $X\sim\mathrm{Binomial}(R,p)$ enter through U. We know $X$ by counting verified U positives with a missed first successor. Since $H=D_++X$, the positive total equals $H+R-X$.

For observed $x$, retain each integer $r\in[x,N]$ whose binomial distribution with parameters $(r,p)$ gives both inclusive tails at $x$ probability at least $\alpha/2$. Let $r_-,r_+$ be the extreme retained values. Report
\begin{equation}
 [H+r_- -x,\ H+r_+ -x]/N .
 \label{eq:ci}
\end{equation}
Intersect with verified-label bounds and use those bounds on an empty set. Inverting the tests gives marginal coverage of at least $1-\alpha$. At $p=1/17$ and 95\% confidence, $x=0$ still permits $\lfloor\log(.025)/\log(16/17)\rfloor=60$ unseen positives before physical constraints. Seeing no positive missed by \emph{every} mask is insufficient to set $x=0$. Incomplete verification or follow-up requires the extension in Supplement S5.

\begin{figure*}[!t]
\centering\includegraphics[width=.98\textwidth]{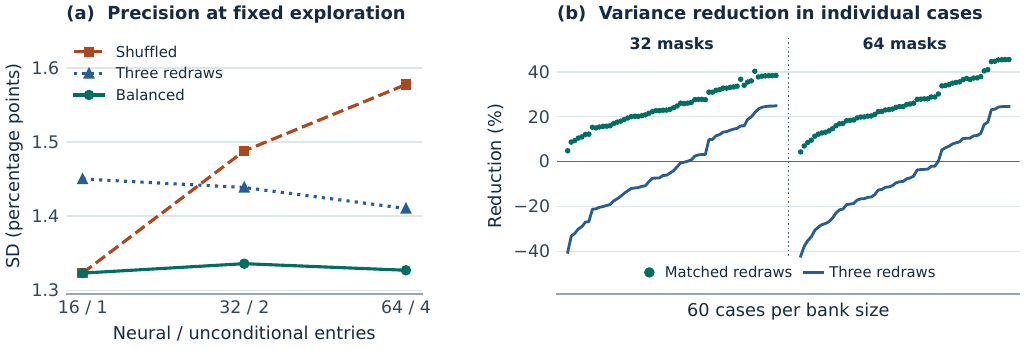}
\caption{EuroSAT at unconditional probability $1/17$. (a) Shuffling loses precision as the bank grows. Balancing keeps the SD close to 1.33 percentage points. (b) Each position represents one case, sorted within size by the reduction against three cached independent returns (line). Dots compare the same balanced rule against cached redraws optimized for each case and start type at matched expected work. Positive values favor balancing.}
\label{fig:precision}
\end{figure*}

\section{Experiments}
\subsection{Images, masks and units of analysis}
The main pools are the complete CIFAR-10, coarse CIFAR-100 and MNIST test sets~\cite{cifar,mnist}, with 10,000 images each. Each of the 40 classes defines a binary target. We separately examine five fine CIFAR-100 targets at 1\% prevalence and a 2,700-image EuroSAT RGB test split with ten land-use classes~\cite{euro}. The latter changes the imagery substantially. The split offers no guarantee of geographic independence.

We freeze DeiT-Tiny/16, DINO ViT-S/16 and ViT-B/16. For each target we train a logistic probe on full-token features from 5,000 disjoint training images. At screening, a mask retains 64 of the 196 patch tokens after positional embeddings are added. A nonnegative logit proposes verification. The dataset label supplies the verification outcome. Verification costs are counts of label requests. No human response time enters the measurements.

Each dataset has three shared random banks of 16 masks per backbone. EuroSAT also has three image-dependent banks using patch contrast, and two independent shared banks at each of 32 and 64 masks. For $B=16,32,64$ we use $A=1,2,4$ respectively to keep unconditional exploration at $1/17$. The larger banks contain newly drawn masks. The change in bank size was planned. We derived the balanced rule after observing the reversal under shuffling. Its evaluation is a retrospective, paired analysis of these banks.

\begin{table}[!t]
\centering\footnotesize
\caption{Units and aggregation. A case combines a target, backbone and bank. Repeated cases share images.}
\label{tab:units}
\begin{tabular}{@{}p{.28\columnwidth}p{.61\columnwidth}@{}}
\toprule
Analysis & Unit and summary\\
\midrule
Design variance & 705 cases. Average inside each dataset--backbone cell, then equally across cells.\\
Large-bank work & 60 EuroSAT cases per size. Average exact expectations, 20 cases per backbone.\\
Live timing & 90 blocks. Median of two paired time ratios within block, then median over blocks.\\
Flexible labels & 495 cases per resource design. Same cell weighting as design variance.\\
Intervals & Counts and width quantiles over 180 live and 495 capped first returns.\\
\bottomrule
\end{tabular}
\end{table}

We record one binary decision per image, mask and target. The resulting histograms give the number of positives at each multiplicity and determine design variances exactly, without averaging errors over a small number of realized acquisitions. Timing runs preceded construction of the exhaustive panel. Table~\ref{tab:units} separates the evidence types. The main analysis weights nine dataset--backbone cells equally. The other collections use three cells each, separately by bank size and style. Reductions compare mean variances. We report the square root of the mean prevalence variance as the pooled standard deviation (SD). Counts of improvements describe heterogeneity across overlapping cases.

\subsection{From recognition multiplicity to layout}
At 16 masks, one shuffled return reduces variance relative to one independent return by 42.1\% on the main pools, 46.6\% on fine targets and 44.5\% on standard EuroSAT. Positives missed by every neural mask make up 18.4\%, 39.7\% and 21.0\% of the respective positive populations. They account for 81.9\%, 92.5\% and 88.5\% of the absolute savings. For such an image the only way back to a proposal is to complete the circle. This makes its returned weight exact.

At 16, 32 and 64 masks, the mean expected EuroSAT verification counts are 324.9, 323.8 and 325.0. Against one independent return the shuffled reduction falls from 44.5\% to 28.7\% and 16.6\%. Against three independent returns, the shuffled rule changes from 16.7\% lower variance to 7.0\% and 25.1\% higher variance. It loses all 120 larger-bank comparisons at these respective costs.

On the \emph{same} banks, balancing reduces variance relative to shuffling in all 120 comparisons. Theorem~\ref{thm:balance} accounts for the direction. The reductions in mean variance are 19.4\% at 32 masks and 29.3\% at 64 masks. Individual reductions range from 0.5\% to 24.9\% and from 1.7\% to 37.3\%. Absolute precision tells a complementary story. Balanced SDs are 1.323, 1.336 and 1.327 percentage points (pp), respectively (Fig.~\ref{fig:precision}a). Increasing the bank size alone buys little precision in this experiment.

\subsection{Comparison at equal expected work}
\label{sec:matched}
A cached independent draw can hit a known result, whereas circular traversal inspects distinct neural indices. We therefore match on \emph{fresh masked executions}. For each case we give the comparator the audited histogram of positive multiplicities to optimize the distribution of the number of independent returns. It chooses the count before the first follow-up draw and averages the waiting times. Its expected execution budget equals that of one circular return. A stronger version chooses different distributions for U and neural starts and shares the budget across both. These are retrospective benchmarks. The balanced procedure receives no histogram.

\begin{table}[!t]
\centering\footnotesize
\caption{Variance reduction (\%) from one balanced return. Common and split optimize cached redraw counts per case at the same expected work. Split uses start type. The final column compares three redraws at their own cost.}
\label{tab:match}
\begin{tabular*}{\columnwidth}{@{\extracolsep{\fill}}lrrrrr@{}}
\toprule
Collection & Masks & Cases & Common & Split & Three\\
\midrule
Main &16&360&30.6&20.1&13.1\\
Fine &16&45&33.7&19.9&19.9\\
EuroSAT, contrast &16&90&26.6&16.6&17.0\\
EuroSAT &16&90&24.8&15.9&16.7\\
EuroSAT &32&60&35.3&32.7&13.8\\
EuroSAT &64&60&38.0&37.1&11.5\\
\bottomrule
\end{tabular*}
\end{table}

The balanced variance lies below both optimized values in all 705 cases (Table~\ref{tab:match}). The smallest relative margin against the split comparator is 0.48\%. We verified the ranking using a relaxation favorable to the comparator, allowing zero weight noise at the cost of 1,024 returns to bound every larger count (Supplement S2). This comparison covers mixtures specified by case and start type. It does not cover arbitrary data-dependent choices or allocation by an auxiliary image score.

Three independent returns use more expected executions than one balanced return in all 120 larger-bank cases. They nevertheless offer an important alternative when computation is available. Balancing beats them in only 26/60 cases at 32 masks and 21/60 at 64 masks (Fig.~\ref{fig:precision}b). At 64 masks it reduces mean variance by 16.9\% for DeiT-Tiny but increases it by 8.9\% for DINO and 1.8\% for ViT-B. Large absolute savings on difficult cases explain why the ratio of means can favor balancing while the typical comparison favors three returns.

Other uses of computation also matter. On the main 16-mask pools a second successor lowers mean count variance from 4,113 to 3,697 at an increase from 10,196 to 10,833 expected executions including the screen. Exact enumeration achieves 3,551 at 15,914 executions. At the work of one return, a selective enumeration rule using a center fitted to the \emph{target} histogram improves on the circular estimate in 21/360 main cases, by at most 2.82\% (Supplement S2). The evidence supports a default within a stated design, while leaving room for better choices with additional information.

\begin{figure*}[!t]
\centering\includegraphics[width=.98\textwidth]{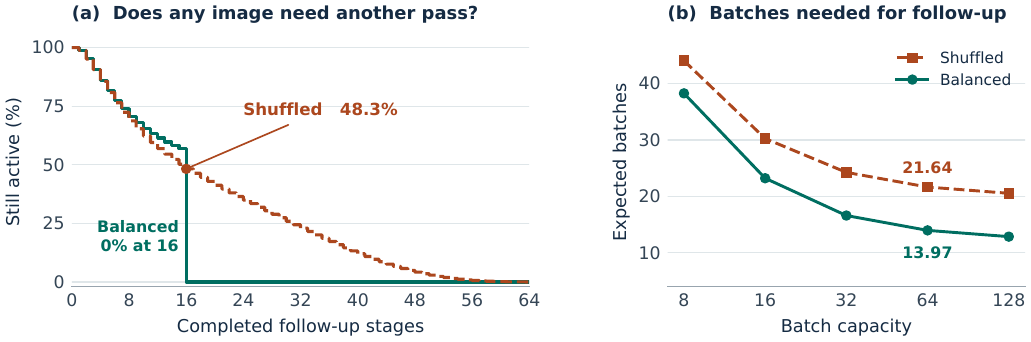}
\caption{Finishing the 64-mask EuroSAT tasks. (a) Probability that at least one image still needs evaluation after each active image has received up to the indicated number of calls. The curves cross. Balancing eliminates the long tail even though more tasks can remain active just before stage 16. (b) Expected follow-up batches under synchronous execution. Both designs use 254.1 expected neural evaluations after screening. Values come from finite probability sums on the recorded banks, averaged across 60 cases.}
\label{fig:completion}
\end{figure*}

\subsection{How much work remains at the end of a batch?}
Let $s_i(t)=\Pr(C_i>t)$ for an independent first return on image $i$. Taking the difference of adjacent expected positive parts in (\ref{eq:cpart}) gives this probability. The chance of at least one unfinished image is
\begin{equation}
 \Pr(\max_i C_i>t)=1-\prod_i[1-s_i(t)].
 \label{eq:max}
\end{equation}
Summing over $t\ge0$ gives the expected maximum depth. A synchronous scheduler advances every active image by one neural call per stage. With capacity $m_b$ and $U_t$ active images after $t$ stages, it needs $\lceil U_t/m_b\rceil$ batches at the next stage. We compute its expectation by convolving the independent counts in each multiplicity group (Supplement S3).

\begin{table}[!t]
\centering\footnotesize
\caption{Exact design expectations on EuroSAT. The first four rows concern follow-up alone. Batch capacity is 64. The last row includes screening. Each column averages 60 cases.}
\label{tab:work}
\begin{tabular*}{\columnwidth}{@{\extracolsep{\fill}}lrrrr@{}}
\toprule
&\multicolumn{2}{c}{32 masks}&\multicolumn{2}{c}{64 masks}\\
\cmidrule(lr){2-3}\cmidrule(lr){4-5}
& Shuffle & Balance & Shuffle & Balance\\
\midrule
Neural calls &254.12&254.12&254.12&254.12\\
Maximum depth, mean &17.09&12.11&19.75&12.08\\
Any depth $>16$ (\%) &49.4&0&48.3&0\\
Follow-up batches &18.97&14.00&21.64&13.97\\
Total batches &59.03&54.05&61.70&54.02\\
\bottomrule
\end{tabular*}
\end{table}

The distinction between an extreme possibility and a frequent event is substantial (Table~\ref{tab:work}). On the 64-mask banks the chance that the shuffled procedure needs a seventeenth stage is 48.3\% on average. Only 1.60 images per task on average remain at that point. With balancing, every path has finished. The mean maximum falls by 38.9\%. At capacity 64 this corresponds to 35.5\% fewer expected follow-up batches and 12.4\% fewer batches including screening. Figure~\ref{fig:completion} shows the dependence on capacity. At capacity one the expected batch counts coincide.

The decrease in expected maximum depth ranges from 0.6\% to 62.3\% across the 64-mask cases. Absolute differences are small when almost every positive is easy to recognize. A system that fills idle slots from other work can absorb part of the imbalance. The calculations apply to a stated schedule and do not predict a proportional change in elapsed time.

\subsection{A limit that forces a choice}
We evaluated (\ref{eq:reserve}) analytically on the large banks, with all proposals verified. We set aside 256, 512 or 1,024 neural calls \emph{after} screening. These sensitivity settings start near the mean unrestricted follow-up count and double twice. We integrate over the starts, the uniform sample of verified positives and all return paths by a finite recursion (Supplement S4).

With 64 masks and 256 available calls, a shuffle reserves four complete paths, whereas balancing can reserve sixteen. A control gives balancing only four slots. The pooled prevalence SD drops from 5.30 to 4.42 pp at the same four slots and the same 14.52 expected calls. Using all sixteen slots lowers it further to 2.38 pp at 54.66 expected calls. The latter comparison has a common hard ceiling and different expenditure. The conservative reservation binds whenever more positives are verified than can be followed. This happens with probability 93.9\% on average even with sixteen slots. Large amounts of unused work are the price of reserving every path up front. The calculation illustrates feasibility and its statistical cost, without implying optimal scheduling.

\subsection{What was measured on the GPU}
We timed 1,260 live acquisitions on a Tesla T4, with seven methods in 90 blocks and two repetitions per block. All used 16 masks, where balancing and uniform shuffling coincide in law. The arms shared starts and verification sets within each repetition. We randomized execution order and reversed it for the second repetition with fresh acquisition keys. Timing included mask construction, preprocessing, transfers, scheduling, inference, label lookup and tracing. The model was resident, images were decoded and each arm began with an empty decision cache.

An optimized redraw implementation skips runs of known misses while retaining their count in the weight (Supplement S3). Table~\ref{tab:time} compares elapsed time with this implementation. On the main pools one circular return was faster in 3 of 27 blocks against one independent return and in 26 of 27 against three. Thus one circular return could cost slightly more time than a cached independent return even when it reduced variance.

\begin{table}[!t]
\centering\footnotesize
\caption{Live Tesla T4 times on 16-mask banks. Each entry is the median paired ratio of circular to accelerated cached redraw time, with the interquartile range across blocks. Below one favors the circular return.}
\label{tab:time}
\begin{tabular*}{\columnwidth}{@{\extracolsep{\fill}}lrrr@{}}
\toprule
Collection & Blocks & One redraw & Three redraws\\
\midrule
Main &27&1.013 [1.005, 1.026]&0.894 [0.878, 0.965]\\
Fine &9&1.000 [0.994, 1.011]&0.989 [0.986, 0.996]\\
EuroSAT &27&1.013 [0.997, 1.036]&0.908 [0.859, 0.965]\\
Contrast &27&1.026 [1.004, 1.050]&0.923 [0.901, 0.950]\\
\bottomrule
\end{tabular*}
\end{table}

All 1,260 traces reproduced the bank decisions. The stage calculation using the actual per-image neural counts recovered the logged batch count in all 180 live single-return runs. This checks how the scheduler counted batches. The 32- and 64-mask comparisons in Table~\ref{tab:work} use the same scheduling rule, with no live measurements at those sizes.

\subsection{The cost of restricting verification}
The fixed-screen comparison assumes that verification requests cannot be reassigned. To test the importance of this restriction, we compared methods allowed to reach previously unverified images on 495 standard 16-mask cases. We fixed deployment totals of $1.2N$ masked scores and 12\% of $N$ labels for CIFAR-10, MNIST and EuroSAT, 8\% for coarse CIFAR-100 and 3\% for fine targets. The reference uses capped circular acquisition on a random 80\% of the pool and spends the balance on probability sampling and residual correction on the remainder. This hybrid exhausts both budgets.

Using the same totals across the whole pool, a score-stratified audit of screen misses reduced estimated design risk by 42.4\% on the main collections. A fitted stratified difference estimator with 2,500 additional development labels reduced it by 47.8\%. For the fine targets the latter gain of 38.7\% became a 62.8\% increase in risk with only 100 development examples. Supplementary Sections S6--S7 separate allocation from calibration and compare with the realized expenditure of the pure circular design. These experiments use measured scores and benchmark labels. They illustrate the value of changing the sample when that option exists.

\section{Discussion}
\subsection{How to use the result}
\textbf{First check the log.} The initial index must have been drawn uniformly. Retain its identity, the mask bank or its reproducible seed, the threshold and the model version. A stored class prediction alone is insufficient. Verify that every image had a route into the sample. Adding an unconditional entry after verification cannot recover images that had no chance to enter.

\textbf{For one return, balance by default.} Count the guaranteed entries, distribute them as evenly as possible, and randomize the other identities independently per image. No pilot estimate of the miss distribution is needed. With a single U, use the ordinary shuffle. With four U entries and 64 masks, reserve at most 16 calls per complete path. Record steps separately from network executions. When the budget is tight, choose a probability sample of paths before starting them.

\textbf{Report precision as well as workload.} In a live acquisition for CIFAR-100 fine class 0 (DINO, seed 36233, second repetition), 693 requests yielded 73 positives, none confirmed to be missed by all neural masks. The weighted count was 97. No U positive missed its first neural successor, so (\ref{eq:ci}) gave $[73,133]$. The true count was 100, including 12 positives missed by every mask. Across the 45 capped fine cases, median 95\% interval width was 4.72 pp at 1\% prevalence. A large relative variance reduction can leave an estimate too imprecise for its intended use. The interval covered the truth in 49/54 unrestricted standard EuroSAT runs. These live runs share images. Direct integration on all 90 standard 16-mask EuroSAT banks gives at least 95.89\% marginal design coverage in each case (Supplement S5).

\textbf{If labels can move, reconsider the screen.} Auditing a previously unverified image can reduce uncertainty about who was missed. Re-evaluating a verified image can only refine its weight. Compare these options under the relevant costs, including any labels spent on development.

\subsection{Limits and conclusion}
The result assumes correct labels, stable indexed decisions and a fixed threshold. Verification errors, model drift and human response times require separate evaluation. The layout theorem concerns one successor and unknown miss identities. Useful information about individual masks could favor another order. The larger banks come from one satellite benchmark and motivated the layout itself. An independent large-bank study with live synchronized and continuously refilled queues would establish how much of the predicted batch reduction survives in service.

A visual screen fixes which images reach the verifier. It still leaves a choice about how to evaluate their weights. The lengths of the gaps between proposals govern both the variance of those weights and the work left on unfinished images. Spacing the known proposals evenly controls both quantities while preserving the original verification requests and expected neural work.

\section*{Data and code availability}
The code and replication records are available at \\ \PreprintCodeLink. Supplement S8 lists the data splits, model sources and audit scope.

\section*{Acknowledgment}
OpenAI ChatGPT and Codex assisted in drafting and revising all sections and the supplement and developing analysis code.
\IEEEtriggeratref{5}


\begin{thebibliography}{20}\small
\bibitem{ht} D. G. Horvitz and D. J. Thompson, \lq\lq A generalization of sampling without replacement from a finite universe,'' \emph{J. Amer. Statist. Assoc.}, vol. 47, pp. 663--685, 1952.
\bibitem{fatt} L. Fattorini, \lq\lq Applying the Horvitz--Thompson criterion in complex designs: A computer-intensive perspective for estimating inclusion probabilities,'' \emph{Biometrika}, vol. 93, pp. 269--278, 2006.
\bibitem{fatta} L. Fattorini, \lq\lq An adaptive algorithm for estimating inclusion probabilities and performing the Horvitz--Thompson criterion in complex designs,'' \emph{Comput. Stat.}, vol. 24, pp. 623--639, 2009.
\bibitem{neu} G. Neu and G. Bart\'ok, \lq\lq Importance weighting without importance weights: An efficient algorithm for combinatorial semi-bandits,'' \emph{J. Mach. Learn. Res.}, vol. 17, no. 154, pp. 1--21, 2016.
\bibitem{coch} L. H. Madow, \lq\lq Systematic sampling and its relation to other sampling designs,'' \emph{J. Amer. Statist. Assoc.}, vol. 41, pp. 204--217, 1946.
\bibitem{gap} B. Panahbehagh and J. Brown, \lq\lq Gap-based inverse sampling,'' \emph{Commun. Statist. Theory Methods}, vol. 46, pp. 9651--9661, 2017.
\bibitem{oneill} B. O'Neill, \lq\lq The distribution of order statistics under sampling without replacement,'' \emph{J. Stat. Theory Appl.}, vol. 24, pp. 663--698, 2025.
\bibitem{naiman} D. Q. Naiman and F. Torcaso, \lq\lq To replace or not to replace in finite population sampling,'' arXiv:1606.01782, 2016.
\bibitem{vit} A. Dosovitskiy \emph{et al.}, \lq\lq An image is worth 16x16 words: Transformers for image recognition at scale,'' in \emph{Proc. ICLR}, 2021.
\bibitem{deit} H. Touvron \emph{et al.}, \lq\lq Training data-efficient image transformers \& distillation through attention,'' in \emph{Proc. ICML}, 2021.
\bibitem{dino} M. Caron \emph{et al.}, \lq\lq Emerging properties in self-supervised vision transformers,'' in \emph{Proc. ICCV}, 2021.
\bibitem{pacmac} V. Prabhu, S. Yenamandra, A. Singh, and J. Hoffman, \lq\lq Adapting self-supervised vision transformers by probing attention-conditioned masking consistency,'' arXiv:2206.08222, 2022.
\bibitem{kossen} J. Kossen, S. Farquhar, Y. Gal, and T. Rainforth, \lq\lq Active testing: Sample-efficient model evaluation,'' in \emph{Proc. ICML}, 2021, pp. 5753--5763.
\bibitem{active} T. Zrnic and E. J. Candès, \lq\lq Active statistical inference,'' in \emph{Proc. ICML}, 2024, pp. 62993--63010.
\bibitem{sarndal} C.-E. S\"arndal, B. Swensson, and J. Wretman, \emph{Model Assisted Survey Sampling}. Springer, 1992.
\bibitem{ppi} A. N. Angelopoulos, S. Bates, C. Fannjiang, M. I. Jordan, and T. Zrnic, \lq\lq Prediction-powered inference,'' \emph{Science}, vol. 382, pp. 669--674, 2023.
\bibitem{calibeat} L. van der Laan and M. van der Laan, \lq\lq Calibeating prediction-powered inference,'' arXiv:2604.21260, 2026.
\bibitem{amppi} N. Brawand \emph{et al.}, \lq\lq Active multiple-prediction-powered inference,'' arXiv:2605.08429, 2026.
\bibitem{ce} S. Wu and P. Resnick, \lq\lq Calibrate-extrapolate: Rethinking prevalence estimation with black box classifiers,'' arXiv:2401.09329, 2024.
\bibitem{cifar} A. Krizhevsky, \lq\lq Learning multiple layers of features from tiny images,'' University of Toronto, Tech. Rep., 2009.
\bibitem{mnist} Y. LeCun, L. Bottou, Y. Bengio, and P. Haffner, \lq\lq Gradient-based learning applied to document recognition,'' \emph{Proc. IEEE}, vol. 86, pp. 2278--2324, 1998.
\bibitem{euro} P. Helber, B. Bischke, A. Dengel, and D. Borth, \lq\lq EuroSAT: A novel dataset and deep learning benchmark for land use and land cover classification,'' \emph{IEEE J. Sel. Topics Appl. Earth Observ. Remote Sens.}, vol. 12, pp. 2217--2226, 2019.
\end{thebibliography}
\end{document}


\hd{S1 \quad CIRCULAR RETURNS}{The weight of a verified positive}
\textit{Companion to When Is It Worth Recognizing an Image Again? Balanced Circular Returns for Visual Screening.} Sections S1--S4 give the calculations for weights, matched work, completion and hard caps. Sections S5--S8 give interval construction, flexible-label comparisons and replication details.

\sub{A shuffled return}
Fix a population positive. Write $K$ for the number of proposals in $M$ entries and $D=M-K$. At a uniformly chosen start the unconditional count contribution $Z$ is zero on a miss. On a hit it equals the gap to the next proposal. For integer $0\le t\le D$,
\[
 \E\pos{Z-t}=\binom{D}{t}\bigg/\binom{M}{t}
 =\binom{M-t}{K}\bigg/\binom{M}{K}.
\]
Indeed, for each position to count after $t$ moves, the preceding $t$ positions must be misses. Averaging the indicator over the random circle gives this probability. This is also obtained by summing the first-gap tail in Section 3.3 and multiplying by $K/M$. The value at zero is one. Since $z(z-1)=2\sum_{t\ge1}\pos{z-t}$ for integer $z\ge0$, summing the last binomial coefficients gives $2\binom{M}{K+1}/\binom{M}{K}=2D/(K+1)$. For $K=1$ the only proposing start yields $M$ deterministically. Omitting the closing move would underestimate the contribution by $1/M$ in expectation.

\sub{A check using a random block}
Suppose $B=Ab$. Choose the block containing the uniform start, counting its leading U as part of the block. The number of neural proposals $J$ in it has the hypergeometric distribution for $b$ draws from $B$ masks containing $h=B-D$ hits. The next U plays the role of the leading U on closure. Conditional on $J$, the block is a shuffled circle of size $b+1$ for the first gap, with mean contribution one. Therefore
\[
 V_{\rm bal}(D)=\sum_{j=0}^b
 \frac{\binom hj\binom D{b-j}}{\binom Bb}\,\frac{2(b-j)}{j+2}.
\]
Both calculations agree for every $D$ in the three bank sizes. Only the evaluation uses $h$.

\sub{A logged start with unequal lengths}
Write $B=Aq+r$, $0\le r<A$. Use $r$ blocks of length $q+1$ and the remaining $A-r$ of length $q$. Randomly assign the U identities as well as the neural identities. A known U start precedes a long block with probability $r/A$. A known neural start lies in a long block with probability $r(q+1)/B$. In the latter construction, choose a uniform slot in the selected block, excluding zero-length blocks. Draw the unvisited suffix as an ordered sample without replacement from the other masks. Stop at the first neural proposal or at the U boundary, counting that boundary once. The empty suffix gives weight one. This includes $B<A$.

The conditional construction avoids materializing decisions in the skipped prefix. In general, the expected weight conditional on the \emph{identity} of the start can differ from $M/K$. The mean over proposing starts is $M/K$. This distinction matters when comparing rules that route by start type.

We enumerated 89,084 configurations with $1\le B\le 8$, $1\le A\le4$, one fixed U and all choices of remaining U positions and neural miss sets. For each placement and miss count we integrated over starts and miss sets. Both positive-part identities held in integer arithmetic. We also checked the execution tails against an independent count by start type on all large-bank multiplicities. The workload calculations use finite sums.

\newpage
\hd{S2 \quad MATCHED WORK}{What the redraw comparator can choose}
\sub{Counting fresh executions}
For one case let $n_k$ count positives with multiplicity $k$, $z_k=M/k$ and $w_k=z_k-1$. The expected masses reaching follow-up via U and via a neural hit are $p_{0k}=n_k A/M$ and $p_{1k}=n_k(k-A)/M$. For start type $s\in\{0,1\}$ choose an integer $r\ge1$ before observing further decisions. Average $r$ independent geometric waiting times on that image. A draw of a cached index counts in its waiting time. The expected work and variance in excess of the common selection term, aggregated over this start type, are
\begin{align*}
 x_{sr}&=\sum_{k:p_{sk}>0}p_{sk}\left[(k-A-s)\{1-(1-1/k)^r\}
 +(M-k)\{1-(k/(k+1))^r\}\right],\\
 u_{sr}&=\frac1r\sum_k p_{sk}z_k(z_k-1).
\end{align*}
Each return ends at a uniform proposal. A particular unknown hit therefore remains unseen with probability $(1-1/k)^r$. A given miss is avoided until a hit with probability $k/(k+1)$ per return. Only the initial neural hit is already cached in the second start group. These facts give the first line. The second follows from the geometric variance and independence of draws, including across returns.

\sub{Two optimization problems}
Let $\lambda_{sr}\ge0$ sum to one over $r$ for each $s$. Minimize
\[
 \sum_k n_k w_k+\sum_{s,r}\lambda_{sr}u_{sr}
 \qquad\text{subject to}\qquad
 \sum_{s,r}\lambda_{sr}x_{sr}\le\frac{B}{M}\sum_k n_k.
\]
The common version adds $\lambda_{0r}=\lambda_{1r}$. Both versions allow a different optimizer in every case. The distributions depend on the audited histogram, never on a particular image's unobserved $k$. Each selected image draws its own action independently. Both versions use the identical initial screen and label requests. The budget is an expectation over the design, including the screen.

For $r=1,\ldots,1024$ keep the exact points. A limiting action with zero excess variance and cost of full enumeration, $\sum_k p_{sk}(B-s)$, gives an upper bound on the infimum. For a lower bound place that same zero-noise action at cost $x_{s,1024}$. It improves weakly on every omitted action. In the common version the limiting action is shared. In double precision the largest relative difference between bounds was below $2\times10^{-12}$. Even the favorable lower bound exceeded balanced variance in all 705 cases. These are numerical checks for this family.

\sub{Selective enumeration and an extra successor}
For the 16-mask sensitivity check, split starts as above. Write $c_s=\sum_k p_{sk}z_k/\sum_k p_{sk}$ in each occupied group. Enumerate with probability $a_s$ and report $c_s+J(z_k-c_s)/a_s$, where $J$ is the enumeration indicator. Set $a_s$ to the ratio of the group's expected shuffled work to its enumeration cost. Per selected image those costs are $\min(z_k,16)-s/(k-1)$ and $16-s$, with the fraction zero for a U start. The conditional excess variance is $(a_s^{-1}-1)(z_k-c_s)^2$. Retain the shuffled rule if this comparison disfavors enumeration. This target-informed sensitivity check improved on one gap in 21/360 main and 9/90 standard EuroSAT cases. For the two-successor comparison use half the distance to the second further proposal or the enumerated reciprocal on exhaustion. For $k>2$, its second hit at position $t$ has mass $(t-1)\binom{16-t}{k-3}/\binom{16}{k-1}$. The analysis code sums this distribution directly.
\newpage
\hd{S3 \quad COMPUTATIONAL WORK}{From individual paths to a finished pool}
\sub{A probability calculation for a synchronized queue}
For a positive with $D$ misses, write $a_t=\E\pos{C-t}$. Under a shuffle,
\[
 a_t=\frac{B-t}{M}\frac{\binom Dt}{\binom{M-1}t},\qquad 0\le t\le B .
\]
To see this, count each neural endpoint whose preceding $t$ positions are misses. A proposing endpoint permits all $D$ misses in the preceding run. A missed endpoint permits $D-1$. Hence the numerator before simplification is $(B-D)\binom Dt+D\binom{D-1}t$, taking the second term to be zero for $D=0$. For a balanced layout use Theorem 1. Put $a_{B+1}=0$. The probability of needing evaluation $t+1$ is $s(t)=a_t-a_{t+1}$. These probabilities include the cost of zero on missed starts.

Let $n_k$ count positives with $k$ proposals and $s_k$ denote the corresponding tail. The probability generating function for the number $U_t$ active after $t$ stages is
\[
 L_t(z)=\prod_k[1-s_k(t)+s_k(t)z]^{n_k}.
\]
The expected maximum depth is $\sum_{t=0}^{B-1}[1-L_t(0)]$. At batch capacity $m_b$, sum $\lceil j/m_b\rceil [z^j]L_t(z)$ over $j$ and $t$ for the expected number of follow-up batches. Independence across stages is unnecessary. The screen adds $\E\lceil Y/m_b\rceil$ with $Y\sim{\rm Binomial}(N,B/M)$. At $m_b=64$ and $N=2700$ this is 40.055 batches. Repeated numerical checks are excluded.

\begin{center}\small
\begin{tabular*}{.96\linewidth}{@{\extracolsep{\fill}}lrrrrrr@{}}
\toprule
Batch capacity & 1 & 8 & 16 & 32 & 64 & 128\\
\midrule
32 masks, shuffled &254.12&41.76&27.63&21.55&18.97&17.88\\
32 masks, balanced &254.12&38.24&23.22&16.60&14.00&12.90\\
64 masks, shuffled &254.12&44.02&30.23&24.24&21.64&20.54\\
64 masks, balanced &254.12&38.24&23.20&16.60&13.97&12.86\\
\bottomrule
\end{tabular*}
\end{center}
{\small Expected follow-up batches, equally weighted across the 60 EuroSAT cases per size. Each stage packs the currently active images before the next stage begins. An asynchronous queue would require a different model.}

\sub{The hardware comparison}
We timed the first, second and third circular successors, cached independent redraws with one and three returns, and their two accelerated equivalents. Circular paths use the enumerated reciprocal if exhausted. With $d_0$ known misses, the accelerated code draws a geometric waiting time with success probability $(M-d_0)/M$ and a uniform index among the survivors, including cached successes. It charges every skipped draw to the weight. This reproduces the independent-return distribution. The median paired time ratio for accelerated versus ordinary cached single redraws was 0.998 on the main pools and 0.999 on standard EuroSAT.

The live runs used target zero for the main and fine collections, and targets 0, 3 and 8 for both EuroSAT bank styles. Per repetition the arms shared starts and verification sets. Reversed method order in the second repetition mitigates order effects. A numerical check re-evaluated near-threshold logits at batch size one. The tolerance was $5\times10^{-4}$ around zero. The 1,598 checks entered elapsed time separately from the logged masked batch counts. We recovered those counts for all 180 first-return paths from the screen count and the number of images needing each follow-up stage.
\newpage
\hd{S4 \quad HARD LIMITS}{When only some paths can be reserved}
\sub{One group under a fixed follow-up allowance}
Suppose every proposal is verified. For each of the $H$ verified positives, couple an unrestricted potential weight $W_i$ and its work $C_i$. Conditional on these paths, (\ref{eq:local}) below is the same estimate as the single-group rule in the paper because $H+(H/f)\sum_{i\in\mathcal S}(W_i-1)=(H/f)\sum_{i\in\mathcal S}W_i$. With $T=\sum W_i$, $Q=\sum W_i^2$ and $U=\sum C_i$ over verified positives,
\begin{equation}
 \widehat T_f=\frac Hf\sum_{i\in\mathcal S} W_i,\qquad
 \V(\widehat T_f\mid\text{paths})=
 \left(\frac Hf-1\right)\frac{HQ-T^2}{H-1}.
 \label{eq:local}
\end{equation}
This is the simple random sampling variance for a total. Use zero variance for a census or $H\le1$ and zero work for $H=0$. The conditional expected work is $fU/H$ when $H>0$. Averaging the displayed variance and adding $\V T$ gives the count variance. Divide by $N^2$ for prevalence.

We integrate these terms without drawing samples. At each possible $H$, store probability mass $p$ and the unnormalized moments of $T,Q,T^2,U$, denoted by $a,b,c,e$. For a population positive with proposal probability $q$, unrestricted count variance $v$ and expected work $u=B/M$, add $(1-q)$ times the state at the old index. One index higher, add
\[
 (qp,\ qa+p,\ qb+(1+v)p,\ qc+2a+(1+v)p,\ qe+up).
\]
Start at $H=0$ with unit mass and zero moments. This recursion uses independence across images and $\E Z^2=1+v$. For an allowance $F$ reserve $s=\lfloor F/d\rfloor$ slots and take $f=\min(s,H)$. Binding means $H>s$, even if the sampled paths use fewer calls than reserved.

\begin{center}\small
\begin{tabular*}{.98\linewidth}{@{\extracolsep{\fill}}rr rrr rrr r@{}}
\toprule
&&\multicolumn{3}{c}{Shuffled}&\multicolumn{3}{c}{Balanced}&Same slots\\
\cmidrule(lr){3-5}\cmidrule(lr){6-8}
$B$&$F$&Slots&Calls&SD&Slots&Calls&SD&Bal.\ SD\\
\midrule
32&256&8&29.39&3.60&16&55.40&2.39&3.22\\
32&512&16&55.40&2.65&32&90.68&1.84&2.39\\
32&1,024&32&90.68&2.03&64&132.74&1.52&1.84\\
64&256&4&14.52&5.30&16&54.66&2.38&4.42\\
64&512&8&28.96&3.82&32&89.87&1.83&3.21\\
64&1,024&16&54.66&2.80&64&132.62&1.51&2.38\\
\bottomrule
\end{tabular*}
\end{center}
{\small Calls are expected follow-up executions. SD is in percentage points. The last column gives the balanced rule the shuffled slot count and thus the same expected work. These are analytical sensitivity comparisons on the measured EuroSAT banks. The larger ceiling can still bind because every selected path is reserved at its maximum length.}

\sub{Reusing a reservation across groups}
After any label subsampling, partition verified positives before follow-up. If $s\ge1$ slots are available, form at most $s$ nonempty groups. With $F'$ calls remaining and $u$ future groups, sample between one and $\min(g,\lfloor F'/d\rfloor-u)$ positives uniformly from the current group of size $g$. Choose this number before observing the group's new results. Apply $g/f$ to the sum of sampled excesses in that group. Conditional unbiasedness at each step permits unused calls to pass to the next group. This is the procedure for the separate 16-mask study in S6.
\newpage
\hd{S5 \quad INFERENCE}{Intervals under incomplete observation}
\sub{Bounds for unknown positives after verification sampling}
The interval in the article couples one independent uniform potential neural draw to each image. For $B=Ab$ the balanced layout makes that draw observable on the first step after an unconditional positive. Let $H_\star$ be the population total of positive proposals and let $X$ count the unconditional positive proposals that miss the first potential neural draw. The positive count is $H_\star+R-X$, with $X\sim\mathrm{Binomial}(R,1/(b+1))$ conditional on potential neural choices, before conditioning on proposals.

Given $L$ proposals, $m$ are sampled without replacement. Let $H$ verify positive, $x$ be observed misses among sampled unconditional positives and $u$ count sampled unconditional positives whose first neural result is unknown. Use inclusive 99\% hypergeometric inversions with population $L$ and sample size $m$. Invert $H$ for $H_\star$. For $X$ take the lower endpoint at $x$ and upper endpoint at $x+u$. The endpoints are nondecreasing in the sample count by the monotone coupling of simple random samples. This bounds the total regardless of which follow-ups finished. When $L=0$, both proposal totals are zero.

For each possible $X$ invert a 97\% binomial test for $R$ and subtract $X$. The limits on failures $R-X$ are nondecreasing in $X$ before finite-pool truncation. Indeed, the lower endpoint is the lower quantile of failures before the $X$th success, with zero used for $X=0$. The upper endpoint uses the corresponding upper quantile before success $X+1$. Adding a success increases both waiting times under a common Bernoulli sequence. Use inclusive tails at probability boundaries. When the upper trial limit saturates at $N$, allow all $N-L$ unproposed images as possible misses. Combine corresponding endpoints with the bounds on $H_\star$ and intersect with $[H,N-m+H]$. Use physical bounds on an empty intersection. The union bound spends $.01+.01+.03=.05$. This proof does not condition the binomial stage on the observed proposal count.

\sub{Marginal coverage and observed widths}
In the unrestricted case, the distribution of $R$ is given by the coefficients of
\[
 \prod_{i:y_i=1}[(1-D_i/B)+(D_i/B)z].
\]
For each coefficient indexed by $r$ sum the binomial probabilities of $x$ passing the two inclusive tail tests for that $r$. The resulting weighted average is the exact coverage before intersections and fallback. Physical bounds cannot remove the truth. A fallback can only increase coverage. The minimum over all 90 standard 16-mask EuroSAT cases is 95.892\%. This finite sum uses measured multiplicities for evaluation only. Deployment needs neither the coefficients nor the full panel.

\begin{center}\small
\begin{tabular*}{\linewidth}{@{\extracolsep{\fill}}lrrrr@{}}
\toprule
Acquisition & Contained & Median width & 90th pct. & No singleton / hidden\\
\midrule
Main, unrestricted &51/54&2.69&4.23&13 / 7\\
Fine, unrestricted &18/18&1.34&1.65&5 / 5\\
EuroSAT, unrestricted &49/54&7.07&9.67&11 / 11\\
Contrast, unrestricted &53/54&6.85&10.17&13 / 13\\
Main, capped &356/360&4.73&6.53&53 / 41\\
Fine, capped &45/45&4.72&5.55&14 / 14\\
EuroSAT, capped &89/90&9.11&12.56&38 / 31\\
\bottomrule
\end{tabular*}
\end{center}
{\small Widths are in percentage points. The last column gives the number without a confirmed singleton and how many of those contained at least one, respectively. All observed pure circular acquisitions followed every verified positive. One live interval excluded its own point estimate. The interval inverts a different statistic. There is no requirement that it contain that estimate.}
\newpage
\hd{S6 \quad ACQUISITION POLICIES}{Changing which images receive labels}
\sub{Capped circular benchmark}
In the 16-mask acquisition study we used the grouped version from S4. For a realized set $\mathcal P$ of $L$ proposals take a simple random sample of $m$ to verify. Form groups of verified positives before follow-up. If $s$ complete traces are affordable and $H>s$, the implementation makes $\min(s,\lceil H/\max(1,\lfloor s/2\rfloor)\rceil)$ balanced groups after a random ordering. Otherwise there is one group. Reserve one trace per future group. Choose the largest affordable $f$ for the current group, drawing uniformly before observing its outcomes.

For $A=1$, the single U makes every neural assignment equivalent in law to a full shuffle up to rotation. Write $z_i=M/K_i$, $\sigma_i^2=z_i(z_i-1)(K_i-1)/(K_i+1)$ and $S^2$ for a finite-population variance with divisor size minus one. For the capped circular method we estimate design variance by
\[
 \frac{\sum_i y_i(z_i-1)}{N^2}
 +\left(\frac{L}{N}\right)^2\frac{1-m/L}{m}S^2_{\mathcal P,yz}
 +\left(\frac{L}{mN}\right)^2
 \left[\frac{m}{L}\sum_{i\in\mathcal P}y_i\sigma_i^2+
 \sum_{g>f}g(g/f-1)\left(S^2_{g,z}+\overline{\sigma^2}_g\right)\right].
\]
A census term is zero. When $L=0$ only the first term remains. The first term integrates over initial selection. The second is the verification variance for exact reciprocals. The bracket integrates the baseline return noise over verification, then adds the actual excess due to group subsampling. Conditional group errors have zero mean given the history and known starts. This gives unbiasedness of the risk estimate even when later sampling fractions depend on earlier work. It requires the complete bank and reference labels. All 495 pure and 495 core paths followed every verified positive. None used the $g>f$ contribution.

\sub{Two ways to match spending}
Predetermined totals are 1,200 labels for each CIFAR-10 or MNIST task, 800 for coarse CIFAR-100, 300 for fine targets and 324 for EuroSAT. Masked-score counts are 12,000 or 3,240. Reserve one fifth of the pool before acquisition. Cap the circular core at $\lfloor .8m\rfloor$ labels and $N$ scores. Its unused balance leaves between one and six scores per reserve image on average, with at least one label and enough reserve images. Distribute counts as evenly as possible, giving the remainder to a random subset. Sample reserve labels uniformly to estimate a residual mean. Because the reserve estimator is unbiased conditional on the earlier history, the risk estimate is $.8^2 V_{\rm core}+.2^2 V_{\rm reserve}$. The split itself adds no variance of the conditional mean of the combined estimator.

Under the second design the capped circular policy screens the whole pool at up to $1.5N$ scores. Its realized label and score counts alone determine the competitors' budgets. No case is removed. Equal-cell mean realized labels and calls are 952.18 and 10,068.70 on the main pools, 275.06 and 2,769.33 on EuroSAT, and 300 and 9,454.20 on fine classes. When fewer than $N$ scores are available, score a uniform subset and use 0.5 elsewhere. This is a paired resource comparison, with no assertion of an independently predetermined total.

\sub{Residual risk}
For fixed scores $a_i$, partition the pool into strata of sizes $N_g$. Sample $n_g\ge1$ labels uniformly without replacement in each occupied stratum. With $s_g$ the labeled subset, use the standard difference estimate
\[
  \widehat\pi_{\rm diff}=\frac1N\left[\sum_i a_i+\sum_g\frac{N_g}{n_g}\sum_{i\in s_g}(y_i-a_i)\right].
\]
The risk conditional on the acquired features is $\sum_g(N_g/N)^2(1-n_g/N_g)S^2_{g,y-a}/n_g$. Its expectation over acquired features is the design variance since the conditional mean is always $\pi$. These risks use complete reference outcomes for evaluation only. Deployment label draws and corresponding squared errors are recorded separately.
\newpage
\hd{S7 \quad ALLOCATION CONTROLS}{When additional images can be verified}
Compare designs using the same numbers of deployment labels and masked scores. The reference differs between the two panels. The first uses a random reserve to spend fixed totals. The second matches the expenditures of the capped screen on the full pool. All entries use $A=1$ and $B=16$. The comparisons use measured decisions and reference labels for evaluation.

\begin{center}\small
\begin{tabular*}{.93\linewidth}{@{\extracolsep{\fill}}lrrr@{}}
\toprule
Alternative & Main & EuroSAT & Fine\\
\midrule
\multicolumn{4}{@{}l}{\emph{Predetermined totals, relative to circular plus reserve}}\\
Raw predictor, uniform labels & $-4.3$ & 26.1 & $-25.9$\\
Score-stratified miss audit &42.4&58.2&34.3\\
Raw predictor, proportional allocation$^\ast$ &14.4&37.7&$-18.5$\\
Fitted predictor, proportional allocation$^\ast$ &16.5&39.8&$-17.0$\\
Raw predictor, fitted allocation$^\ast$ &46.5&64.8&38.5\\
Fitted predictor, fitted allocation$^\ast$ &47.8&65.4&38.7\\
Uncertainty-routed extra scores &49.9&66.8&40.7\\
\midrule
\multicolumn{4}{@{}l}{\emph{Realized totals, relative to capped circular alone}}\\
Score-stratified miss audit &31.2&42.9&24.2\\
Fitted predictor, fitted allocation &37.5&51.5&28.1\\
\bottomrule
\multicolumn{4}{@{}l}{\scriptsize $^\ast$Same strata, fitted using 2,500 labeled development images.}\\
\end{tabular*}
\end{center}
{\small Reduction in estimated design risk (\%). Positive values favor the alternative. Each panel weights dataset--backbone cells equally within a collection. Counts are 360 main, 90 EuroSAT and 45 fine cases. Setup work is additional.}

\sub{Where the improvement comes from}
Holding the fitted predictor and partition fixed, replacing proportional allocation by fitted allocation reduced mean main risk by 37.5\%. Holding fitted allocation fixed, replacing the raw predictor by the fitted predictor reduced it by 2.3\%. EuroSAT reductions were 42.5\% and 1.8\%. These percentages use their respective controls as denominators. In the first panel, leaving out one main dataset at a time gave fitted-policy reductions from 44.8\% to 52.2\% relative to the hybrid reference. Using squared errors of the realized main acquisitions gave reductions of 50.2\% and 48.6\% for the fitted rule in the two panels.

\sub{Development data}
With 500 and 100 ordinary development examples, the fitted-policy reductions against the predetermined reference fell to 44.1\% and 34.6\% on the main pools. The fine-target results changed to 1.8\% lower and 62.8\% higher risk. A 100-example development sample contained no positives in 36/45 fine cases. Shared images make these dependent observations. With 2,500 examples drawn from the darkest quarter of a separate candidate set, the reductions were 46.1\% on the main pools and 41.3\% on EuroSAT.

An audit of screen misses can exploit label access that the fixed-screen problem excludes. The calibration and routing controls additionally require labeled development data. The deployment comparisons therefore leave a separate decision about the value of obtaining those data.
\newpage
\hd{S8 \quad IMPLEMENTATION}{Recognition records and replication}
\sub{Image and scoring protocol}
Training, development and test indices are disjoint. The standard development set follows the 5,000 probe rows in the training permutation. The shifted set uses the darkest 2,500 of the next 10,000 candidates, ranked by mean raw pixel value without labels. It therefore additionally scans 10,000 images. CIFAR-100 fine classes are IDs 0, 20, 40, 60 and 80. The split permutation seeds are 26031 for training and 26032 for testing. The 16-mask bank seeds are 26033, 36233 and 46233. The 32-mask seeds are 81001 and 81002 and the 64-mask seeds are 91001 and 91002. We use the pinned Hugging Face mirrors of all four datasets and timm checkpoints for DeiT and DINO listed in the plan. ViT-B uses torchvision IMAGENET1K\_V1.

Each frozen encoder uses its checkpoint preprocessing and 224-pixel inputs. The full-token logistic probe uses $C=.1$. Shared masks retain the 64 lowest random ranks among 196 patch tokens. Image-dependent masks use exponential ranks divided by patch weights. For patch $j$, let $s_j$ be the square root of the mean of the within-channel pixel variances. Its weight is $0.25+\min(4,s_j/(\bar s+10^{-6}))$, with $\bar s$ the image mean of $s_j$. Tokens retain positional information and original spatial order. Verification returns the benchmark class indicator. Two score outputs per development image are materialized and shared. The operational development budget for the full fitted rule under predetermined totals is 2,500 additional labels and 3,000 requested scores. Exhaustive panel construction, unused development scores and common probe setup are separate study costs.

\sub{Flexible allocation details}
Use the average of sigmoid scores over distinct requested masks. Give each image one score before distributing additional scores as evenly as possible. The routed version assigns the extra 20\% to those closest to 0.5 on the first score. Fit logistic calibration on development logits of the averaged probabilities. Quantiles $.25,.50,.75,.90,.96,.99$ define up to seven strata. Within stratum $g$ fit a slope toward one using centered scores and labels, adding $.05$ to the cross-product numerator and the squared-score denominator. Use the local mean label as intercept at the local mean score. Estimate residual variance by adding five times the larger of the pooled development label variance and .005 to the residual sum of squares and dividing by the stratum size plus five.

Give each occupied stratum one label, then allocate by largest available decrease in $(N_g\widehat S_g)^2/n_g$ subject to capacity. The proportional control uses equal fitted dispersions. Raw-score controls keep the fitted strata. One-class fits use smoothed prevalence and uniform label sampling. This fallback occurred in 36 fine cases with 100 examples and nine shifted EuroSAT cases. The separate audit comparator uses initial proposals and splits ranked misses into the upper tenth, next 40\% and lower half. It uses the same discrete allocator with fixed priorities $1,1,.5,.2$ and raw residuals.

\sub{Validation scope}
All 249 file checksums passed. We reconstructed 705 histograms, 1,260 live traces, 990 capped paths and 675 intervals. The 6,435 flexible samples match their hashes and totals. Checks on 4,455 development-assisted records reproduce the partitions and local slopes or identify their fallback. The reference code passed every proposing start in a fixed balanced order on 8,100 EuroSAT positive image--bank records. Flexible risk fields were checked against paired tables. Independent residual replay needs the continuous target logits retained outside the archive.

\sub{Figure 1}
MNIST target zero, DINO, bank 26033, first repetition. Rows 9902, 4329 and 3322 of the original test split illustrate immediate return, delayed return and closure. IDs are zero based. U has ID 16.